%% file: main.tex
\documentclass[10pt,twocolumn,letterpaper]{article}

\usepackage[pagenumbers]{cvpr}

\input{preamble}

\definecolor{cvprblue}{rgb}{0.21,0.49,0.74}
\usepackage[pagebackref,breaklinks,colorlinks,allcolors=cvprblue]{hyperref}
\usepackage{placeins}

\def\confName{CVPR}
\def\confYear{2027}

\title{EmbedWarp: Transform the Embedding, Not the Input}

\author{Fatma Müge Tekin$^{1,*}$ \quad
Anwai Archit$^{1,2,*,\dagger}$ \quad
Constantin Pape$^{1,2,3}$\\
{\small $^{1}$Institute of Computer Science, University of G\"{o}ttingen, Germany}\\
{\small $^{2}$Max Planck Institute for Multidisciplinary Sciences G\"{o}ttingen, Machine Intelligence in the Life
Sciences}\\
{\small $^{3}$CAIMed - Lower Saxony Center for AI \& Causal Methods in Medicine, G\"{o}ttingen}
}

\begin{document}
\maketitle
\iftoggle{cvprfinal}{{\let\thefootnote\relax
\expandafter\def\csname @makefntext\endcsname#1{\noindent#1}                  
\footnotetext{$^{*}$Equal contribution.}
\footnotetext{$^{\dagger}$Corresponding author: \texttt{anwai.archit@uni-goettingen.de}}}}{}
\input{sec/0_abstract}
\input{sec/1_intro}
\input{sec/2_methods}
\input{sec/3_results}
\input{sec/4_LLM}
\FloatBarrier
{
    \small
    \bibliographystyle{ieeenat_fullname}
    \bibliography{main}
}

\input{sec/X_suppl}

\end{document}

%% file: preamble.tex
\usepackage{cuted}

\usepackage{currfile}

\usepackage{caption}

%% file: sec/0_abstract.tex
\begin{abstract}
Vision foundation models have become increasingly effective for segmentation in biomedical imaging. However, their application to volumetric data often requires exploring different spatial orientations on-the-fly to accurately segment structures with complex geometries. Since these models operate on precomputed image embeddings and lack transformation-equivariant features, changing the input orientation requires expensive re-encoding, limiting the efficiency of interactive workflows. We introduce \textbf{EmbedWarp}, a framework for learning spatial transformations directly in the feature space of vision foundation models. EmbedWarp enables the reuse of existing embeddings across orientations and scales without repeated volumetric encoding. Our approach supports transformations in both 2D and 3D and is designed to accommodate different foundation model architectures. We train EmbedWarp for $\mu$SAM2 and nnInteractive across microscopy and medical imaging, covering automatic and promptable segmentation tasks. For $\mu$SAM2, it closes on average over 90\% of the gap to re-encoding while cutting the runtime by up to 50 times. Overall, EmbedWarp introduces a novel method for pretrained feature adaptation to transformations. Furthermore, it advances foundation model-based applications by enabling fast interactive exploration of orientations in practice. Our code and trained models are available at \url{https://github.com/computational-cell-analytics/embedwarp}.
\end{abstract}

%% file: sec/1_intro.tex
\section{Introduction} \label{sec:intro}

Vision foundation models (VFMs) encode an image into dense embeddings that lightweight heads, such as linear probes or promptable segmentation decoders, reuse for different tasks.
The encoder carries the bulk of parameters and runtime. Caching and reuse of embeddings enables interactive applications.
It relies on a fixed input: once the input is rotated, rescaled, or translated, the cached embeddings are no longer valid because VFMs are in general not equivariant to these transformations. Thus, the input data has to be re-encoded.
For volumetric data, where a change of view requires re-encoding the full volume, this cost dominates the latency of interactive applications.

VFMs have been widely adopted in biomedical imaging. They learn rich representations based on large datasets, either through (weakly) supervised or self-supervised learning, enabling efficient adaptation to different downstream tasks: in a zero-shot manner, by training a linear probe or fine-tuning from few labeled examples, or directly from user input.
Such foundation models have been proposed for several modalities, from histopathology \cite{UNI, PLIP, CONCH}, to microscopy \cite{CellPoseSAM, uSAM1, uSAM2}, to medical imaging \cite{Merlin, MedSAM, MedicoSAM, nnInteractive}.

\begin{figure*}[ht]
  \centering
   \includegraphics[width=\textwidth]{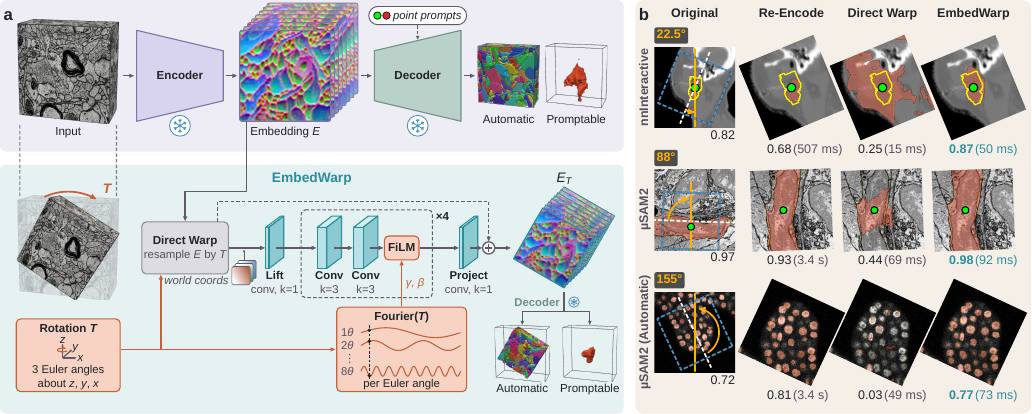}
   \caption{a) (Top) Typical VFM workflow: the encoder is applied once per input image or volume. Embeddings are cached and can be used for automatic or interactive (promptable) segmentation. (Bottom) EmbedWarp's architecture: transformation $T$ (rotation, scaling, translation, or composition) is applied to the embeddings, and a small CNN predicts the embeddings that would result from re-encoding the input under $T$. b) Example results for re-encoding, direct warping, and EmbedWarp for segmentation in CT, electron, and light microscopy. Numbers show the score (Dice in the first row, SA50 in the others), and, in brackets, the runtime per view on a GPU.}
   \label{fig1}
\end{figure*}

An important application of vision foundation models is instance segmentation.
This task is either addressed automatically, segmenting all objects of interest in a zero-shot manner, or through promptable segmentation, segmenting objects based on user prompts, such as points or bounding boxes that indicate objects.
Models for promptable segmentation are typically based on SAM \cite{SAM} and SAM2 \cite{SAM2}.
Domain-specific models include $\mu$SAM 1 and 2 \cite{uSAM1, uSAM2} as well as PathoSAM \cite{PathoSAM} for promptable and automatic segmentation in microscopy and histopathology, and MedSAM 1 and 2 \cite{MedSAM, MedSAM2} as well as MedicoSAM \cite{MedicoSAM} for promptable segmentation in medical imaging. Another popular model for medical imaging, nnInteractive \cite{nnInteractive}, supports volumetric promptable segmentation and is not based on SAM.

Several of these VFMs address volumetric segmentation.
Ultimately, their purpose is to support expert quantification, such as measuring cell volumes in microscopy, or organ and lesion sizes in computed tomography (CT).
For such tasks, experts often adjust the view angle to best match the structure of interest, for example for glands in the neck region (Fig.~\ref{fig1} b) or a vertebra (Fig.~\ref{fig:quali}). Domain-specific image viewers enable this through oblique view alignment \cite{Nolden2013MITK, Pietzsch2015BigDataViewer, Fedorov2012Slicer}.
Promptable segmentation models should also support this mode of operation and be applicable under arbitrary view orientations.
Current models support it only at a very high cost.
They embed the volume once with the image encoder, after which each prompt is processed by the lightweight decoder at low latency.
However, after a rotation, the cached embeddings become invalid: resampling them degrades segmentation quality. Re-encoding the volume takes several seconds per view on a GPU and much longer on a CPU (Fig.~\ref{fig1} b).

We introduce \textbf{EmbedWarp}, a lightweight network that transforms the embeddings of a frozen VFM instead of re-encoding the transformed input (Fig.~\ref{fig1} a).
Given an embedding and a transformation, i.e., composed of rotation, scaling, and translation in 2D or 3D, EmbedWarp resamples the embedding and refines the result with a small CNN conditioned on the transformation parameters.
We train EmbedWarp for two models, $\mu$SAM2 \cite{uSAM2} and nnInteractive \cite{nnInteractive}. For nnInteractive, we additionally introduce a prompt adapter that enables caching its embeddings. EmbedWarp closely matches the segmentation quality of re-encoding at a fraction of the runtime (Fig.~\ref{fig1} b).

Prior work has investigated spatial transformations in feature space.
For example, early work showed that transformations of the input correspond to learnable mappings between CNN features \cite{Lenc2015Equivariance}. Research into transformation-equivariant architectures is well established \cite{Cohen2016GCNN, Weiler2018Steerable3D, Weiler2019E2CNN}.
More recently, feature upsampling methods increase the resolution of VFM embeddings \cite{Fu2024FeatUp, Couairon2025JAFAR, Huang2025LoftUp, Wimmer2026AnyUp, Chambon2026NAF, Seo2026UpsampleAnything}, which benefits dense prediction tasks such as segmentation.
These methods address a single transformation, upsampling, in 2D. EmbedWarp generalizes this to rotation, scaling, and translation in 2D and 3D, such that the transformed embeddings remain usable by the original pretrained decoders.
To our knowledge, it is the first method that learns these spatial transformations for VFM embeddings.

Our contributions are:
\begin{itemize}
    \item Demonstrating that VFM embeddings are not equivariant to rotation and scaling: resampling them directly degrades segmentation quality compared to re-encoding the transformed input (Fig.~\ref{fig1} b, Fig.~\ref{fig:2d_results}).
    \item Introducing EmbedWarp, a lightweight network that predicts VFM embeddings under rotation, scaling, and translation in 2D and 3D (Fig.~\ref{fig1} a).
    \item Evaluating EmbedWarp for microscopy ($\mu$SAM2) and medical imaging (nnInteractive), for promptable ($\mu$SAM2, nnInteractive) and automatic ($\mu$SAM2) instance segmentation, and in 2D ($\mu$SAM2) and 3D ($\mu$SAM2, nnInteractive). In all settings, EmbedWarp closely matches the segmentation quality of re-encoding at a fraction of the runtime.
    \item Comparing feature upsampling with EmbedWarp to AnyUp \cite{Wimmer2026AnyUp}, where it compares favorably.
\end{itemize}
Beyond enabling interactive segmentation, our results show that geometric transformations other than upsampling can be learned in the embedding space of frozen VFMs.

\section{Related Work} \label{sec:related_work}

\paragraph{Feature upsampling.}
VFMs output embeddings at a fraction of the input resolution, which can limit their use for dense prediction.
Feature upsampling methods predict higher-resolution embeddings from the encoder output \cite{Fu2024FeatUp, Suri2024LiFT, Couairon2025JAFAR, Huang2025LoftUp, Ranzinger2025FeatSharp, Wimmer2026AnyUp, Chambon2026NAF, Walmer2026UPLiFT, Seo2026UpsampleAnything, Ding2026RaysUp, Wandel2026ViTUp, Singh2026PixelUp}.
AnyUp~\cite{Wimmer2026AnyUp} and UpsampleAnything~\cite{Seo2026UpsampleAnything} generalize across encoders without encoder-specific training.
These methods address a single transformation, upsampling, and operate only in 2D.
EmbedWarp addresses rotation, scaling, and translation in 2D and 3D, which requires predicting embeddings for content whose orientation relative to the encoder changes.

\paragraph{Transformations in feature space.}
Lenc and Vedaldi~\cite{Lenc2015Equivariance} measured the equivariance of CNN representations by learning mappings between the feature maps of an image and of its transformed version.
Deep Feature Flow~\cite{Zhu2017DFF} propagates backbone features from key frames to other video frames by warping them with a flow field estimated by a jointly trained flow network, which avoids running the backbone on every frame.
EmbedWarp uses a similar principle by transforming features instead of recomputing them. It learns the transformation, since directly warping foundation model embeddings fails under rotation and scaling (Fig.~\ref{fig1} b, Fig.~\ref{fig:2d_results}).

\paragraph{Equivariance and canonicalization.}
Let $f$ denote the image encoder of a VFM and $T$ a spatial transformation of input $x$.
The encoder is equivariant to $T$ if the embedding of transformed inputs can be computed from the embedding of the original input, i.e., if there is an operator $\rho_T$ on the embedding space with $f(T(x)) = \rho_T(f(x))$.
Equivariant architectures fix $\rho_T$ in advance and constrain $f$ such that this equality holds by construction.
Group-equivariant and steerable CNNs achieve this for rotations and translations in 2D \cite{Cohen2016GCNN, Weiler2019E2CNN} and in 3D \cite{Weiler2018Steerable3D}.
Instead, EmbedWarp does not constrain pretrained encoders $f$ and learns $\rho_T$ (see Eq.~\ref{eq1}).

Equivariant architectures have multiple limitations in our setting.
First, current VFMs, including the models studied here, do not build on them, and retraining a foundation model with an equivariant architecture is costly.
Second, every type of transformation has to be built into the architecture.
Scale equivariance requires dedicated constructions \cite{Worrall2019ScaleSpaces, Sosnovik2020SESN}, and since downscaling loses information and cannot be inverted, scaling is modeled as a semigroup rather than a group \cite{Worrall2019ScaleSpaces}.
In addition, the cost of group convolutions grows with the number of discretized rotations, and equivariance only holds exactly for this discrete set \cite{Kaba2023Canonicalization}.
An architecture that is equivariant to arbitrary compositions of rotation, scaling, and translation in 3D is therefore difficult to design and expensive to train.

Canonicalization \cite{Kaba2023Canonicalization, Mondal2023EquiAdapt} obtains equivariance without changing the architecture: a canonicalization network maps each input to a canonical pose, which is then processed by an unconstrained network, whose prediction is transformed back to the input view. Mondal et al.~\cite{Mondal2023EquiAdapt} apply this to VFMs, including SAM, for discrete rotations. They report that continuous rotations are difficult to optimize for images and do not consider scaling. Moreover, in interactive segmentation the user changes the view so that the model processes the data differently, e.g., a zoomed-in view that resolves a small structure at a higher resolution. Canonicalization undoes exactly these changes.

EmbedWarp avoids these limitations.
It is conditioned on parameters of $T$ and handles rotation, scaling, and translation jointly, so their composition is learned from data instead of being built into the architecture.
Since EmbedWarp approximates $f(T(x))$, the decoder receives the embedding of the view chosen by the user, as with re-encoding.

%% file: sec/2_methods.tex
\section{Methods} \label{sec:methods}

We design an architecture and a training procedure that adapt VFM embeddings to spatial transformations of the input. Let $f$ be the encoder of a VFM, $x$ an input image or volume, and $T$ a transformation from a family $\mathcal{T}$. We seek a function $\rho_T$ such that
\begin{equation} \label{eq1}
    \rho_T(f(x)) = f(T(x)),
\end{equation}
for all $T \in \mathcal{T}$. VFM encoders are in general not equivariant to these transformations, so Eq.~\ref{eq1} cannot be satisfied exactly. We instead learn $\rho_T$ such that it holds approximately.
We train four different EmbedWarp versions: a 2D model for light microscopy (LM) and 3D models for LM, electron microscopy (EM), and medical imaging.
The 2D model is trained with isotropic scaling, rotations, and compositions thereof. It is additionally evaluated under translation.
The 3D models are trained and evaluated with 3D rotations.
Hence, $\mathcal{T}$ comprises rotation and isotropic scaling in 2D and Euler rotations in 3D.
Prior work either addresses scaling in 2D or uses equivariant architectures, which satisfy Eq.~\ref{eq1} by construction but require dedicated components, are expensive to train, and have limited support for composition of rotation and scaling (Sec.~\ref{sec:related_work}). In contrast, EmbedWarp keeps the pretrained encoder frozen and learns $\rho_T$.

\subsection{Architecture}

EmbedWarp maps the embedding $E = f(x)$ of a frozen VFM encoder, computed once for the acquired view, to the embedding $E_T$ of the same data under a transformation $T$ (Fig.~\ref{fig1}a). It first resamples $E$ by $T$ (\emph{Direct Warp}), which places every feature where its content moved but leaves the features themselves at the old orientation and scale. Regions that $T$ leaves empty are filled with the encoder's embedding of an empty input rather than zeros. A small CNN then predicts the residual change of the embedding.

As input to the CNN, the resampled embedding is concatenated at each grid position with the \emph{world coordinates} (the original position in the acquired view) and the logarithm of the scale factor. A convolution with kernel size 1 lifts this input to 128 channels in 2D, 64 channels in 3D. Four residual blocks follow, each with two convolutions of kernel size 3 (2D convolutions for the 2D model, 3D for the 3D models), group normalization and GELU activation, and a FiLM layer \cite{Perez2018FiLM} whose scale $\gamma$ and shift $\beta$ are computed from a representation of the transformation. This representation is derived from the rotation angle and scale in 2D and the three Euler angles in 3D. See App.~\ref{sec:app-methods} for details.
Normalization is restricted to the valid region of the view according to $T$. A convolution with kernel size 1 projects back to the embedding width, followed by addition with the resampled embeddings. The projection is initialized to zero, so training starts from Direct Warp. Its output is masked to the valid region before this addition. During inference, $E_T$ serves as input to the decoder for automatic or promptable segmentation. EmbedWarp has 1.27\,M parameters for $\mu$SAM2 in 2D, 0.95\,M for $\mu$SAM2 in 3D, and 0.93\,M for nnInteractive.

\paragraph{VFMs} We use $\mu$SAM2 for microscopy and train three EmbedWarp versions, for 2D LM, 3D LM, and 3D EM. 
In 3D, the image encoder of $\mu$SAM2, a small hierarchical vision transformer (34.3\,M parameters), is applied slice by slice.
The image embeddings (256 channels, $64\times64$ positions) are stacked and EmbedWarp is applied to the corresponding volume representation.
The rotated view is zoomed out to keep the rotated volume in frame.

We use nnInteractive for medical imaging. It supports promptable segmentation. By default, nnInteractive feeds prompts and image data into the encoder, so its embedding has to be recomputed after every prompt. 
EmbedWarp needs an embedding that depends on the image only. We therefore train a lightweight adapter (2.3\,M parameters) that encodes prompts separately, up to the encoder's third stage. 
It is then fused with the prompt-free image embedding, followed by application of the further encoder stages and the decoder. 
The adapter is distilled from nnInteractive on its training data, while nnInteractive's weights stay unchanged. The adapter closely matches nnInteractive; see App.~\ref{sec:app-architecture}.
EmbedWarp operates on the output of the third encoder stage, which has 128 channels and $48^3$ grid positions for a $192^3$ input.
The subsequent encoder stage is fed the embeddings corrected by EmbedWarp.

\begin{figure}[t]
  \centering
  \includegraphics[width=\linewidth]{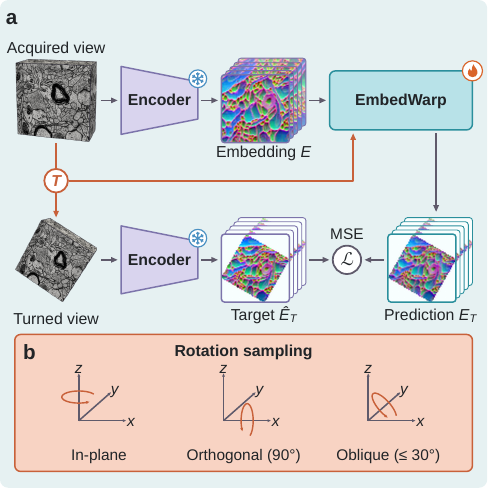}
  \caption{a) EmbedWarp training: the input is encoded, a transformation is sampled and applied to the input, which is then re-encoded. EmbedWarp is applied to the original embedding, and its parameters are updated based on the MSE loss between its prediction and the re-encoded embeddings. b) The 3 different rotations (in-plane, orthogonal, oblique) sampled during 3D training.}
  \label{fig:training}
\end{figure}

EmbedWarp is trained by distilling the encoder, without any labels. For a training sample, we draw a transformation $T$, encode the input to obtain embedding $E$ and encode its transformed view ($\hat{E}_T$, the target), and train EmbedWarp to map $E$ and $T$ to $E_T$. The loss is the mean squared error over the region of the transformed view that is covered in the input. The encoder is frozen, only EmbedWarp's parameters are updated. See Fig.~\ref{fig:training}. All models are trained with AdamW, an initial learning rate of $5\times10^{-4}$, and a weight decay of 0.01. The learning rate is halved after 4 epochs without improvement in the validation loss. The models are trained for 100k iterations using mixed precision on a single A100 GPU; we keep the checkpoint with the best validation loss.

\paragraph{Transformations.} In 2D, we sample a rotation uniformly from $0^\circ$ to $360^\circ$ and a scale factor log-uniformly from $0.5\times$ to $2\times$. The transformation $T$ is the composition of the sampled rotation and scaling.
In 3D, we sample practically relevant rotations rather than uniformly on $SO(3)$: a continuous in-plane rotation along $z$ (60\% of the samples), a rotation by $90^\circ$, $180^\circ$ or $270^\circ$ about one of the three axes (orthogonal reslicing, 25\%), and an oblique tilt of up to $\pm30^\circ$ along $y$ or $x$ (15\%); see Fig.~\ref{fig:training} b. We apply one of these rotations at a time.
The rotation is applied to a canvas around the view, and the view is then cut from the rotated canvas, so that the target contains real image content where available, as in an actual view alignment.

\paragraph{Microscopy.} The EmbedWarp microscopy models are based on $\mu$SAM2, which trained a model for promptable and automatic segmentation of 2D and 3D LM and EM data. Here, we train versions for 2D data, 3D LM data, and 3D EM data. We use the respective parts of $\mu$SAM2's training data, using their exact training and validation splits. The 2D model is trained with views of $1024^2$ pixels in a canvas twice as large and a batch size of 16. The 3D models are trained with views of $64\times512\times512$ voxels that are cut from a $96\times736\times736$ canvas and a batch size of 4.

\paragraph{Medical imaging.} EmbedWarp is trained on nnInteractive's medical training pool (75 datasets, CT, MRI and ultrasound; two volumes per dataset held out for validation), resampled to 1\,mm isotropic spacing. Datasets are sampled uniformly, and views of $192^3$ voxels are cut from a $288^3$ canvas. The batch size is 2.

\subsection{Evaluation Set-up} \label{sec:eval-setup}

\paragraph{Datasets.} For each domain, we evaluate on in-domain (ID) datasets, whose training splits EmbedWarp was trained on (evaluated on held-out volumes), and on out-of-domain (OOD) datasets that neither EmbedWarp nor the respective VFM have seen.
For 2D microscopy, ID: DSB~\cite{Caicedo2019DSB}, LIVECell~\cite{Edlund2021LIVECell}, NeurIPS CellSeg~\cite{Ma2024NeurIPSCellSeg}; OOD: Arvidsson~\cite{Arvidsson2023}, OrgaSegment~\cite{Lefferts2024OrgaSegment}, DeepSeas~\cite{Zargari2023DeepSea}.
For 3D LM, ID: GoNuclear~\cite{Vijayan2024GoNuclear}, NIS3d~\cite{Zheng2023NIS3D}, PlantSeg Root~\cite{Wolny2020PlantSeg}; OOD: PlantSeg Ovules~\cite{Wolny2020PlantSeg}, \textit{Platynereis} Nuclei~\cite{Lalit2021EmbedSeg}, \textit{C.~elegans} Atlas~\cite{Hirsch2020Auxiliary}.
For 3D EM, ID: CREMI~\cite{CREMI2016}, AxonEM~\cite{Wei2021AxonEM}, EMNeuron~\cite{Zhang2024SegNeuron}; OOD: ISBI2012~\cite{ArgandaCarreras2015ISBI}, SynapseWeb~\cite{Harris2015SynapseWeb}, NISB~\cite{Rieger2024NISB}.
For medical imaging, ID: CETUS~\cite{Bernard2016CETUS}, AMOS~\cite{Ji2022AMOS}, HVSMR~\cite{Pace2024HVSMR}, SegRap~\cite{Luo2025SegRap}, Prostate158~\cite{Adams2022Prostate158}; OOD: MM-WHS~\cite{Zhuang2019MMWHS}, CTSpine1K~\cite{Deng2025CTSpine1K}, HaN-Seg~\cite{Podobnik2023HaNSeg}, PDDCA~\cite{Raudaschl2017PDDCA}, STS-3D~\cite{Wang2025STS}. Details about the datasets and splits are given in the App.~\ref{sec:app-data}.

\paragraph{Settings.} Every view is evaluated in four settings:
\emph{Original}, the model on the original view, as the reference performance; \emph{Re-Encode}, the transformed view encoded from scratch; \emph{Direct Warp}, the acquired embedding resampled by $T$; and \emph{EmbedWarp}, our method. Re-Encode, Direct Warp and EmbedWarp see the same rotated view. The scores are computed in the region covered by the original view.

\paragraph{Transformations.} For 2D data, we sweep in-plane rotation angles from $0^\circ$ to $180^\circ$ in steps of $15^\circ$, scaling factor from $0.5\times$ and $2\times$ in multiplicative steps of $\sqrt{2}$ (i.e. $0.5$, $0.71$, $1$, $1.41$, $2$), and translation in shifts of up to 40\% of the image size, in steps of 10\% and in a random direction per image.
For 3D data, we rotate each volume in-plane by an angle drawn uniformly from $0^\circ$ to $360^\circ$ about the $z$-axis, and sweep fixed in-plane angles from $0^\circ$ to $180^\circ$ in steps of $15^\circ$. For 3D medical data, we additionally evaluate orthogonal reslicing by $90^\circ$, $180^\circ$ or $270^\circ$ about one of 3 axes, and oblique tilts up to $\pm30^\circ$ about the $y$- or $x$-axis, with 3 rotations per object in each regime. The angle curve (Fig.~\ref{fig:3d_results} c) averages the in-plane rotations in $20^\circ$ bins of the angle folded to $[0^\circ, 180^\circ]$.

\paragraph{Promptable and automatic segmentation.} For promptable segmentation with $\mu$SAM2 and nnInteractive, we place a positive point prompt at the object's center. We additionally run four correction rounds, each with a positive point in the largest missed component and a negative point in the largest false-positive component. Automatic instance segmentation uses $\mu$SAM2's automatic instance segmentation decoder on the full view.

\paragraph{Metrics.} For microscopy data, we report the segmentation accuracy at an IoU threshold of 0.5 (SA50) for LM, and the CREMI score for EM ($\sqrt{\text{VOI}\cdot\text{ARAND}}$, lower is better). To enable comparison across evaluation settings, we report promptable and automatic segmentation with the same metric, by merging all objects obtained from promptable segmentation into an instance segmentation and evaluating it.
For medical imaging data, we report the Dice score.
To summarize the gap between native re-encoding and EmbedWarp, we report the \emph{gap closed},
\begin{equation}
  \text{Gap closed} = \frac{s_{\text{EmbedWarp}} - s_{\text{Direct Warp}}}{s_{\text{Re-Encode}} - s_{\text{Direct Warp}}},
\end{equation}
where $s$ is the score (Dice, SA50, or CREMI score), multiplied by 100 to obtain a percentage. It is 0\% for a method no better than resampling, 100\% for one as good as re-encoding, and larger than 100\% for scores better than re-encoding.

%% file: sec/3_results.tex
\section{Results} \label{sec:results}

We evaluate EmbedWarp in 2D and 3D, analyse its runtime, investigate architecture choices in an ablation study, and compare EmbedWarp with AnyUp, a feature upsampling method.

\subsection{Evaluation in 2D}

We evaluate the 2D model that was trained on light microscopy data on 3 ID and 3 OOD datasets, for automatic and promptable segmentation. The evaluation reports the mean over transformations and images per dataset as well as the performance curves over transformation parameters.
See Sec.~\ref{sec:eval-setup} for details on the set-up.

\begin{figure}[ht]
  \centering
  \includegraphics[width=\linewidth]{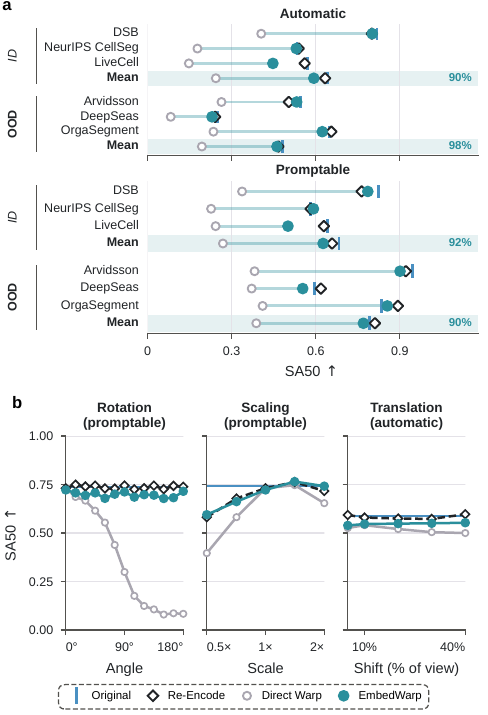}
  \caption{a) Results for 2D microscopy data for 3 ID and 3 OOD datasets, reported as the mean over images and transformations (rotation and scaling). The percentage next to \textbf{Mean} indicates the \textit{Gap closed}. b) Results as a function of angle, scale, and shift; reported as mean over all six datasets.}
  \label{fig:2d_results}
\end{figure}
 
The results are shown in Fig.~\ref{fig:2d_results}:
EmbedWarp closes 90\% to 98\% of the gap between direct warping and re-encoding for automatic segmentation and 90\% to 92\% for promptable segmentation. In contrast, Direct Warp leads to a severe loss in performance across all settings. We also analyze the performance over the range of rotation angles, scale factors, and shifts. Here, both re-encoding and EmbedWarp are robust, whereas Direct Warping degrades with increasing angles and scale factors that deviate from 1$\times$.

\subsection{Evaluation in 3D}

We evaluate 3D models trained for microscopy (LM and EM) as well as medical imaging, on 3 ID and 3 OOD datasets for microscopy, and 5 ID and 5 OOD datasets for medical imaging, respectively. We sweep the Euler angles, one axis at a time, and report the mean over angles and images per dataset. We also analyse the performance over the in-plane rotation angles.
See Sec.~\ref{sec:eval-setup} for details on the set-up.

\begin{figure*}[h]
  \centering
   \includegraphics[width=0.9\textwidth]{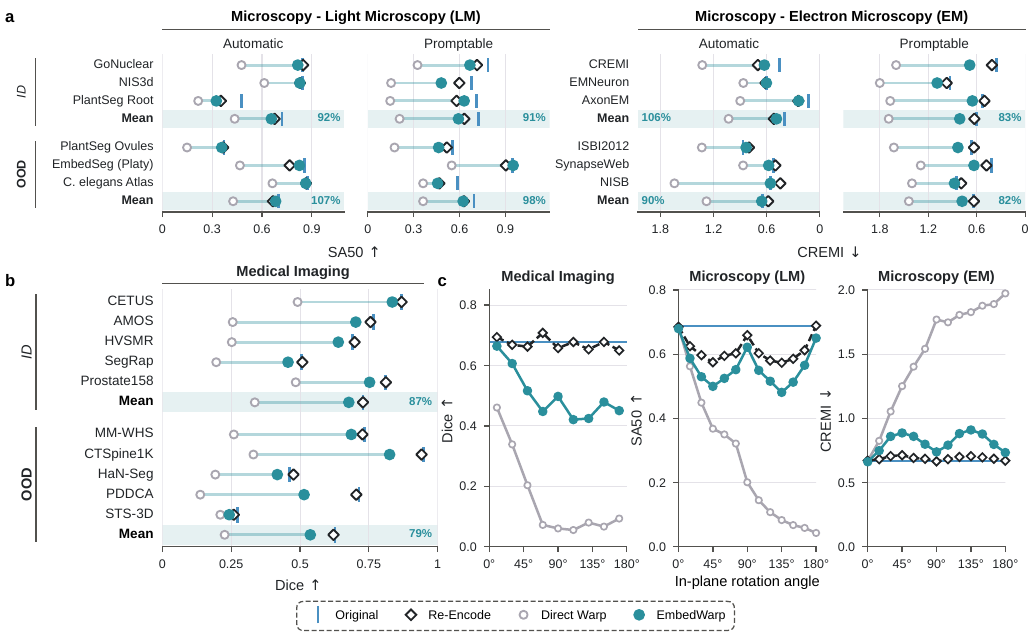}
   \caption{Results for 3D data for 3 different models, reported as the mean over images and rotation angles: a) microscopy (LM, EM), b) medical imaging, using EmbedWarp with a single point prompt. The percentage next to \textbf{Mean} indicates the \textit{Gap closed}. c) Results as a function of in-plane rotation angle; reported as mean over all datasets.}
   \label{fig:3d_results}
\end{figure*}

The results are shown in Fig.~\ref{fig:3d_results}: EmbedWarp closes 90\% to 107\% of the gap between direct warping and re-encoding for automatic segmentation in microscopy, 82\% to 98\% for promptable segmentation in microscopy, and 79\% to 87\% for promptable segmentation in medical images. Direct warping leads to a severe degradation of the performance.
The analysis of performance over rotation angles shows that re-encoding is very robust for medical imaging, EmbedWarp degrades slightly with larger rotations, direct warping degrades already for small angles.
For microscopy, the performance of both re-encoding and EmbedWarp degrades slightly with rotations, while recovering for orthogonal rotations ($90^\circ$ and $180^\circ$); direct warping degrades severely.

\begin{figure*}[h]
  \centering
  \includegraphics[width=\linewidth]{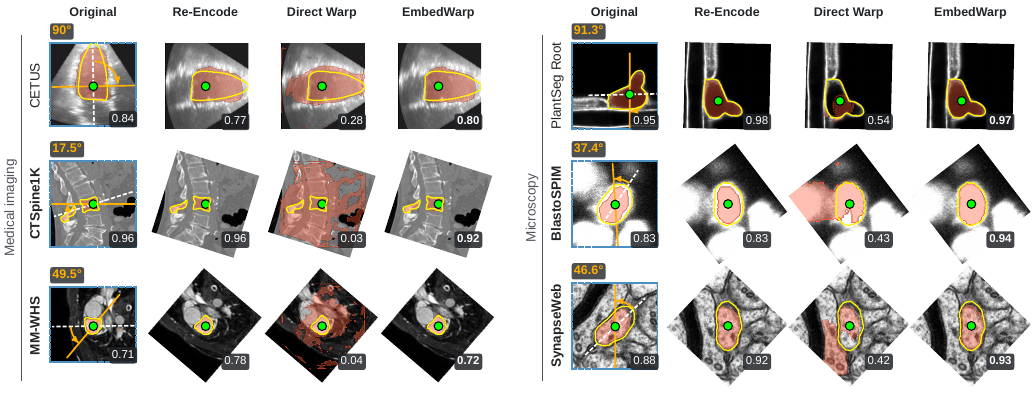}
  \caption{Example results for 3D data showing true object (yellow outline), prompt (green dot), and model prediction (red mask). The number indicates the Dice of the prediction.}
  \label{fig:quali}
\end{figure*}

We show qualitative results for promptable 3D segmentation in Fig.~\ref{fig:quali}. Here, we see that re-encoding and EmbedWarp yield accurate segmentation masks under rotation, whereas direct warping performs poorly.

\subsection{Further Experiments}

\begin{figure}[h]
  \centering
  \includegraphics[width=\linewidth]{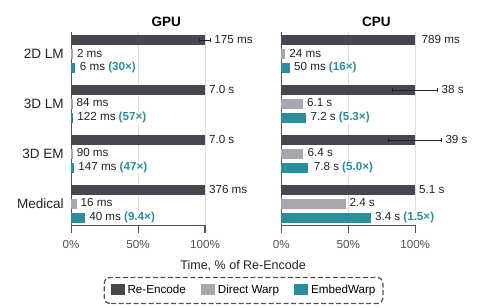}
  \caption{Average runtimes for computing embeddings after transformation of inputs. Reported for re-encoding, direct warping, and EmbedWarp, for the different data modalities under study, on CPU (Intel Xeon Gold 6148) and GPU (NVIDIA A100, MIG slice).}
  \label{fig:runtime}
\end{figure}

\paragraph{Runtime} We evaluate the runtimes of re-encoding, direct warping, and EmbedWarp; see Fig.~\ref{fig:runtime}. EmbedWarp is only negligibly slower than direct warping. For $\mu$SAM2 (2D LM, 3D LM, 3D EM), both approaches are approximately 50$\times$ (GPU) to 5$\times$ (CPU) faster than re-encoding. For nnInteractive, they are only about 10$\times$ to 1.5$\times$ faster. This discrepancy is due to $\mu$SAM2's encoder's independence of prompts, whereas nnInteractive's encoder takes the prompts as input.
We redesigned nnInteractive to decouple parts of the encoder from prompts. Still, later stages of the encoder take the prompt as input and have to be recomputed. 

\begin{figure}[t]
  \centering
  \includegraphics[width=\linewidth]{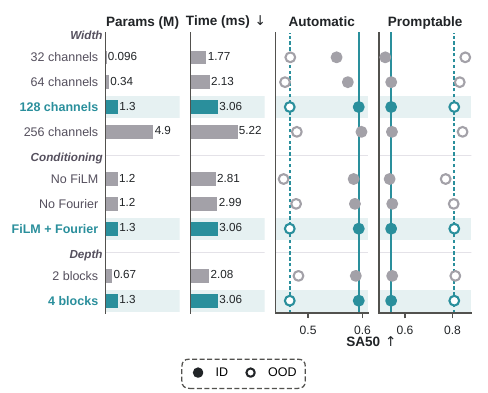}
  \caption{Ablation study of EmbedWarp 2D. Highlights indicate EmbedWarp's default architecture.}
  \label{fig:ablation}
\end{figure}

\paragraph{Ablation Study.} We perform an ablation of EmbedWarp's architecture across number of channels in the convolutions, the use of FiLM and Fourier angle representation, and the number of blocks. We retrain and evaluate the 2D model for each setting. The ablation (Fig.~\ref{fig:ablation}) shows that EmbedWarp is fairly robust to the respective parameter choices, with smaller architectures performing on par or better.

\paragraph{Comparison to AnyUp.} We compare EmbedWarp to AnyUp \cite{Wimmer2026AnyUp} for feature upsampling. We use 2D LM data and $\mu$SAM2. For evaluation, we select the central crop of each image, covering half of its width and height (zoom factor $2\times$), and apply promptable and automatic segmentation to the crop. We compare different strategies to obtain the embeddings of the crop: Re-Encode, where we apply the image encoder to the crop; Direct Warp, where we upsample the embeddings via bilinear interpolation and then extract the area corresponding to the crop; AnyUp, where we upsample embeddings with AnyUp instead; and EmbedWarp, where we use the embeddings and transformation corresponding to the crop as input to EmbedWarp.

\begin{figure}[t]
  \centering
  \includegraphics[width=\linewidth]{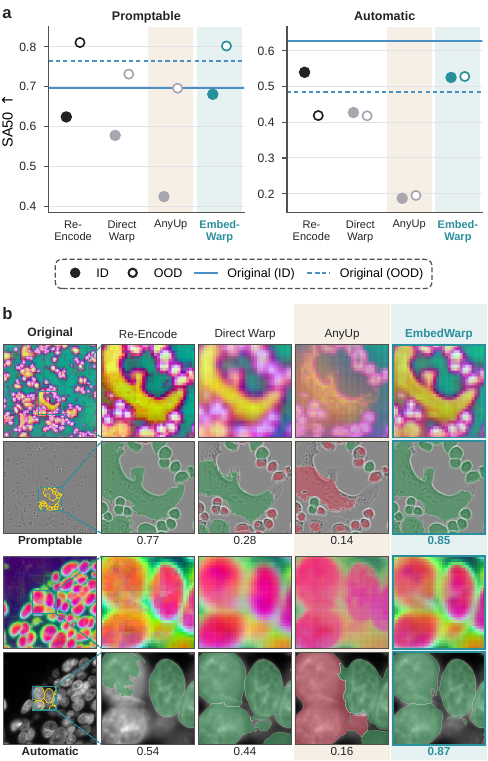}
  \caption{Comparison of feature upsampling approaches. a) quantitative evaluation of promptable and automatic segmentation for upsampled embeddings of a crop, for 2D LM data. b) Qualitative examples for embeddings (top-3 PCA dimensions) and segmentation results after upsampling. For promptable segmentation, we merge the results from one prompt per object into a segmentation; white outlines indicate predicted object boundaries; green masks correctly segmented objects; red masks wrongly segmented ones.}
  \label{fig:any-up}
\end{figure}

We report the results for promptable and automatic segmentation averaged over the 3 ID and 3 OOD datasets (Fig.~\ref{fig:any-up} a). Here, EmbedWarp is the only approach that is on par with or better than (for promptable ID, automatic OOD) re-encoding. The other methods lead to degraded performance, which is severe for AnyUp.

Note that we do not claim broad superiority to AnyUp. It was trained neither on SAM2 features nor on microscopy data (though the paper claims that it is universally applicable). Rather, the results indicate that the EmbedWarp approach is also promising for feature upsampling tasks, in addition to view reorientation, which is our main focus.

\section{Discussion} \label{sec:discussion}

Here, we present EmbedWarp, which learns to adapt VFM embeddings to rotation, scaling, and shifts on the fly.
We trained EmbedWarp models for 2D LM, 3D LM, 3D EM, and 3D medical imaging.
Comprehensive evaluations showed that EmbedWarp performs similarly to re-encoding of the view under rotation, scaling, and shifts (2D), and under Euler rotations (3D), in a fraction of its runtime. We also evaluated feature upsampling with EmbedWarp, where it showed promising results compared to AnyUp.

\paragraph{Limitations and future work.} For promptable segmentation, EmbedWarp relies on cached embeddings that do not depend on prompts. While this is the case for most VFMs for promptable segmentation, nnInteractive does not adhere to this design. We nevertheless chose to include it due to its native 3D encoder (many VFMs stack the representations of a 2D encoder to process volumetric data) and trained a new version of nnInteractive to make the first stages of its encoder independent of prompts. This design explains smaller gains in efficiency for nnInteractive (cf. Fig.~\ref{fig:runtime}).
In addition, we limit the study of transformations in 3D to rotation and do not include scaling and translation yet. This choice was made to simplify the experimental set-up, our method already enables incorporating further transformations in 3D.
Furthermore, a dedicated EmbedWarp model has to be trained per VFM. Generalization to other VFMs is not possible because the embedding dimension is a fixed parameter. Future work could address this limitation by designing embedding dimension independent architectures, similar to AnyUp \cite{Wimmer2026AnyUp} and UpsampleAnything \cite{Seo2026UpsampleAnything} for feature upsampling.

\paragraph{Conclusion.} EmbedWarp is a simple yet highly effective method that generalizes embedding adaptation methods from scaling to scaling, rotation, and translation, and from 2D to 3D. It can easily learn composition of scaling and rotation, unlike rotation-equivariant architectures and canonicalization. Given the wide-spread adoption of VFMs in computer vision, we expect this contribution to be highly relevant, in particular for interactive segmentation applications in biomedical imaging that are built on top of VFMs for promptable segmentation and that support view realignment as a native feature.

\paragraph{Acknowledgements.}
We would like to thank Luca Freckmann, Jonas Altendorf and Sushmita Nair for helpful discussions, Carolin Teuber for proofreading the manuscript, and Julian R\"{u}ger for active high-performance cluster support. The work of Anwai Archit was funded by the Deutsche Forschungsgemeinschaft (DFG, German Research Foundation) - PA 4341/2-1. This work is supported by the Ministry of Science and Culture of Lower Saxony through funds from the program zukunft.niedersachsen of the Volkswagen Foundation for the `CAIMed -- Lower Saxony Center for Artificial Intelligence and Causal Methods in Medicine' project (grant no. ZN4257). It was also supported by the Google Research Scholarship ``Vision Foundation Models for Bioimage Segmentation''. The authors gratefully acknowledge the computing time granted by the KISSKI project and the Resource Allocation Board and provided on the supercomputer Emmy/Grete at NHR-Nord@G\"{o}ttingen as part of the NHR infrastructure. The calculations for this research were conducted with computing resources under the projects kisski\_usam2\_pape and nim00020.

%% file: sec/4_LLM.tex
\section*{LLM Usage Statement}
We used large language models (LLMs), specifically Claude Opus 5.5 (Anthropic) and GPT Sol 6.1 (OpenAI), in the following parts of this work.

\emph{Writing:} LLMs were used to refine the wording of the manuscript, to identify grammatical, typographical, and consistency errors in the text, and to obtain feedback on a draft. All scientific content, claims, and conclusions were written by the authors.

\emph{Related work:} LLMs were used to help identify recent and relevant literature. Every suggested reference was checked against the original publication by the authors before being cited.

\emph{Figures:} LLMs assisted in writing code for generating plots and in formatting results. All numerical values come directly from our experiments and were checked by the authors.

\emph{Code:} LLMs assisted in implementing parts of the code used for our method and experiments. The authors reviewed, tested, and validated all code.

\emph{Experiment planning:} LLMs were used as a discussion aid when planning experiments. The research questions, experimental design, and final choice of experiments were made by the authors.

The authors take full responsibility for all content of this paper.

\newpage

%% file: sec/X_suppl.tex
\clearpage
\maketitlesupplementary

\section{Transformation Representation} \label{sec:app-methods}

EmbedWarp receives transformation $T$ in two forms: a global condition vector (representation of the transformation in the main text) that modulates every residual block, and coordinate channels that tell every grid position where its content comes from.

\paragraph{Condition vector}

Each rotation angle $\theta$ is encoded with Fourier features of $T$ ($\sin k\theta$, $\cos k\theta$ for $k = 1,\dots,8$ per angle). In 2D, $T$ has one rotation angle and one isotropic scale factor $s$. The condition vector concatenates the 16 Fourier features of the angle, the extent $|\cos\theta| + |\sin\theta|$ of the rotated view, and $\log s$, which gives 18 entries. The logarithm makes zooming in and zooming out symmetric. In 3D, $T$ is the rotation $R = R_z R_y R_x$ given by three Euler angles. The condition vector concatenates the 16 Fourier features of each angle and the three extents $\sum_j |R_{ij}|$ of the rotated view along the axes $i$, which gives 51 entries. In every residual block, a linear layer maps the condition vector to FiLM parameters $\gamma$ and $\beta$, one pair per channel, and the block output $h$ is modulated as $(1 + \gamma)\,h + \beta$ before skip connection is added.

\paragraph{Coordinate channels}

The resampled embedding is concatenated with $d + 1$ coordinate channels ($d = 2$ or $3$): the position in the acquired view that each grid position of the transformed view is sampled from, normalized to $[-1, 1]$, and the logarithm of local sampling scale $|\det A|^{1/d}$, where $A$ is the linear part of $T$. These world coordinates are the same for a piece of content regardless of where it appears in the transformed view. The input to first convolution therefore has $256 + 3$ channels for $\mu$SAM2 in 2D, $256 + 4$ for $\mu$SAM2 in 3D, and $128 + 4$ for nnInteractive.

\paragraph{Valid region}

Grid positions of the transformed view that lie outside the acquired view hold no information. They are filled with the encoder's embedding of an empty input, the group normalization layers compute their statistics over the covered positions only, and the loss is evaluated only there.

\paragraph{Shifts}

A shift of the view changes neither the condition vector nor the local sampling scale. It enters only through the resampling of the embedding and through the coordinate channels, which give the shifted source position of every grid position. EmbedWarp is not trained with shifts: during training, the transformed view is always centered on the acquired one. The shifts in our 2D evaluation are therefore a test of generalization.

\section{Architecture Details} \label{sec:app-architecture}

\begin{figure*}[t]
  \centering
  \includegraphics[width=\linewidth]{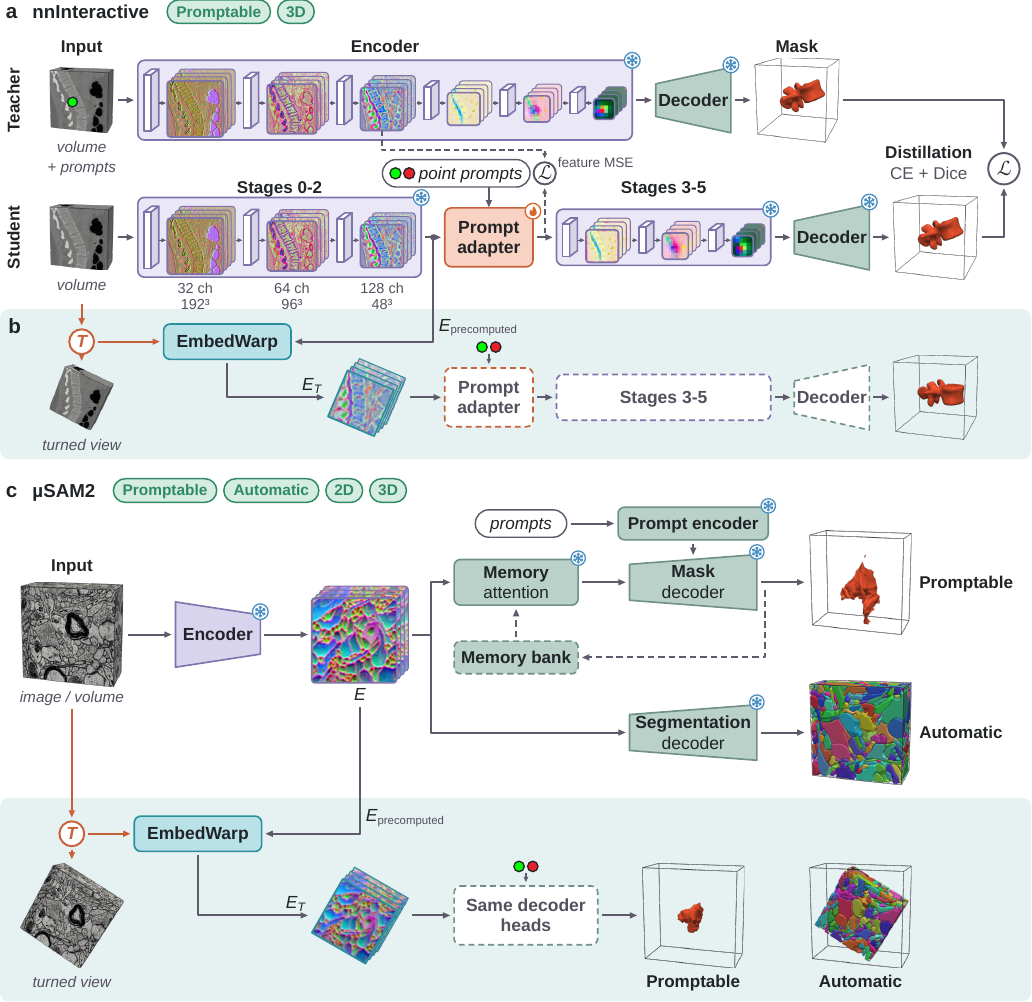}
  \caption{EmbedWarp with two VFMs. a) Prompt adapter for nnInteractive. The original network (teacher) receives the volume and the prompts. The student encodes the volume without prompts up to the third encoder stage; the prompt adapter fuses the prompts into this embedding, followed by the remaining encoder stages and the decoder. The adapter is trained by distillation (cross-entropy, Dice, and a feature loss on the fused embedding). b) For a transformed view, EmbedWarp predicts the embedding $E_T$ from the cached embedding $E$, and prompts are processed as in a). c) $\mu$SAM2 caches the encoder output $E$, which is used for promptable segmentation (prompt encoder, memory attention, and mask decoder) and automatic segmentation (segmentation decoder). For a transformed view, EmbedWarp predicts $E_T$, which is passed to the same decoder heads.}
  \label{fig:detailed-architectures}
\end{figure*}

Fig.~\ref{fig:detailed-architectures} shows how EmbedWarp is combined with the two VFMs.

\paragraph{nnInteractive}

The adapter consists of a prompt encoder with three convolution blocks (32, 64 and 128 channels at full, half and quarter resolution; each a convolution with kernel size 3, instance normalization and leaky ReLU) that processes nnInteractive's seven interaction channels. Its coarsest output is concatenated with the image embedding and fused by a residual block whose last convolution is initialized to zero, so that training starts from the prompt-free embedding. The two finer outputs replace the skip connections that the decoder reads from the first two encoder stages. The output of the second encoder stage (64 channels at $96^3$) is cached together with the embedding and added to its skip connection through a second zero-initialized residual branch, which recovers image detail for small structures. Under a transformation, it is resampled by $T$ without a learned correction. The decoder is initialized from nnInteractive's decoder and stays frozen. The adapter is trained (2.3M trainable parameters in total), while the later encoder stages and all other parts stay frozen. Datasets of the training pool are sampled uniformly, and we keep the checkpoint with the best Dice to the ground truth on two held-out volumes per dataset.

\begin{figure*}[t]
  \centering
  \includegraphics[width=\linewidth]{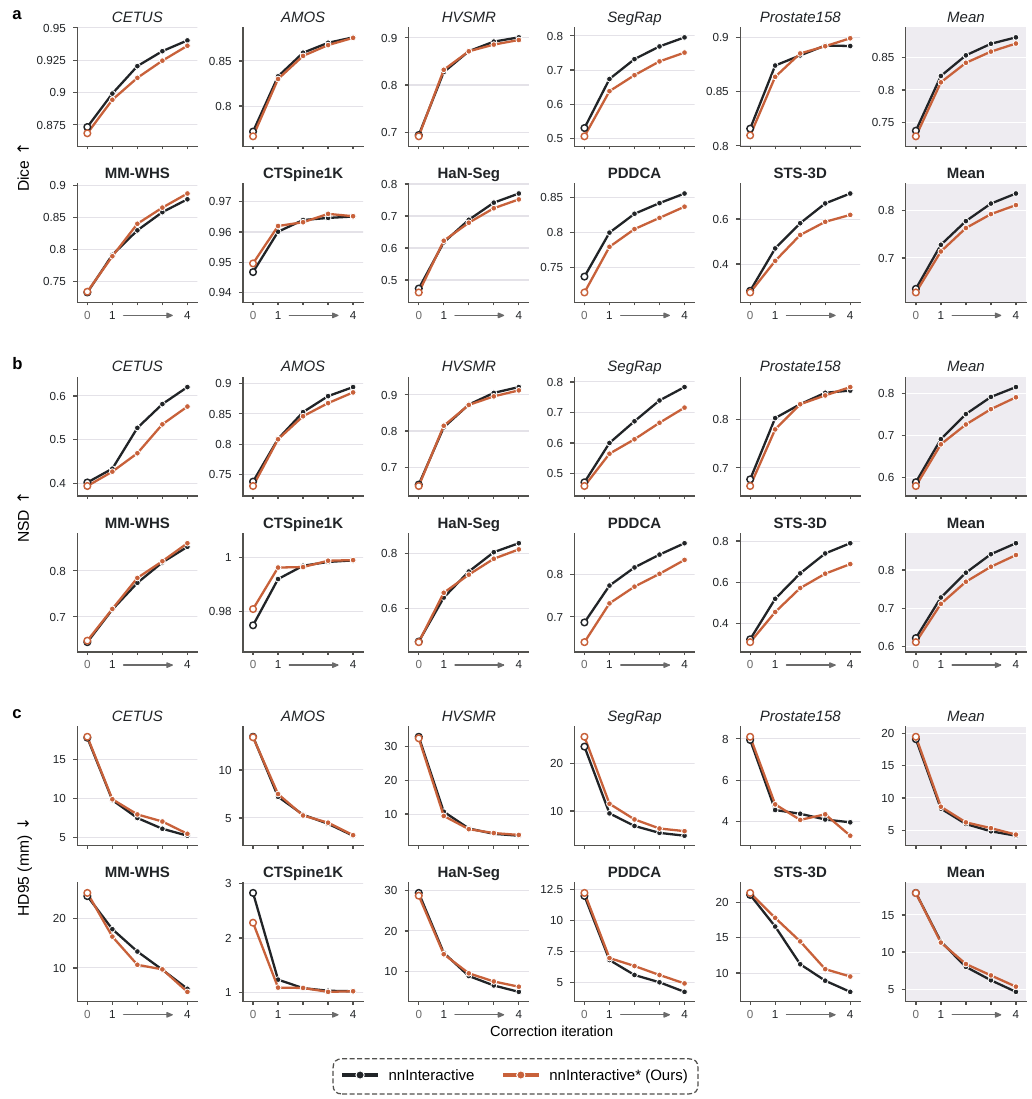}
  \caption{Promptable segmentation with the original nnInteractive and with nnInteractive$^*$, our version with the prompt adapter (Fig.~\ref{fig:detailed-architectures} a), on the acquired (unrotated) views of the medical evaluation datasets. Iteration 0 is a single positive point at the object center; each correction iteration adds one positive and one negative point. a) Dice, b) NSD at 2\,mm, c) HD95 in mm (lower is better). Top rows: ID datasets; bottom rows: OOD datasets, with the mean over the respective datasets in the last column.}
  \label{fig:nni-eval}
\end{figure*}

The original network, with prompts in its input, is the teacher, and the loss combines the cross-entropy to its predicted probabilities, a soft Dice to its mask and the squared error to its prompt-aware embedding at the output of the third encoder stage. The prompts are simulated: a first positive point on the object, followed by up to three correction points, each placed in the larger error region of the adapter's current prediction. We train on $192^3$ crops with batch size 2 for 200k iterations (AdamW, learning rate $10^{-3}$, weight decay $10^{-4}$, warm-up and polynomial decay). With the first point prompt, the adapter is within 0.01 Dice of nnInteractive on average over our benchmark, and within 0.02 after four correction rounds (Fig.~\ref{fig:nni-eval}).

The first three encoder stages, up to the output that EmbedWarp operates on, hold only 4.0\,M of the encoder's 90.3\,M parameters, but they run at the full $192^3$ resolution, whereas EmbedWarp runs at $48^3$.
The view is cut from the surrounding scan, so a rotation needs no zoom.

For medical imaging we use EmbedWarp$^*$, which combines the learned correction with a partial re-encoding. The output of the second encoder stage (64 channels at $96^3$) is cached for the adapter in any case. For rotations of up to $60^\circ$ from the acquired orientation, EmbedWarp$^*$ resamples this output by $T$ and re-runs only the third encoder stage on it, which yields the embedding that EmbedWarp otherwise predicts. This is far cheaper than re-encoding the view, because the first two stages, which run at the highest resolutions, are skipped. For larger rotations, the resampled second-stage features are too far from what the third stage was trained on, and EmbedWarp$^*$ applies the learned correction instead. The two paths are complementary: the partial re-encoding is more accurate for small rotations such as oblique tilts, the learned correction for large ones such as orthogonal reslicing. Tab.~\ref{tab:app-regimes} reports the results per rotation regime. The result is not sensitive to the switching angle; any value between $45^\circ$ and $75^\circ$ gives the same mean Dice at the first point prompt (within 0.001).

The EmbedWarp model for nnInteractive uses 64 channels and four residual blocks. It is trained for 100k iterations on the training pool without ParticleSeg3D, SegThy (ultrasound) and ReSect, whose voxels are far smaller than the 1\,mm grid.

\paragraph{$\mu$SAM2}

We use the $\mu$SAM2 model with the small Hiera backbone and keep all of its weights frozen. Its image encoder maps an input of $1024 \times 1024$ pixels to an embedding with 256 channels and $64 \times 64$ positions. EmbedWarp is applied to this embedding. The two finer feature levels that the mask decoder reads in addition (32 and 64 channels) are resampled by $T$ without a learned correction; automatic segmentation does not use them. The decoders are used as released: the transformed embedding replaces the encoder output for the automatic instance segmentation decoder and for the prompt encoder and mask decoder.

The 2D model uses 128 channels and four residual blocks. Images are normalized to their minimum and maximum over the view before encoding. The 3D models use 64 channels and four residual blocks with 3D convolutions. A view of $64 \times 512 \times 512$ voxels is normalized to its 2nd and 99th percentiles and encoded slice by slice, which gives an embedding volume of $256 \times 64 \times 64 \times 64$. For a rotation $R$, each axis $i$ of the rotated view is zoomed out by $\sum_j |R_{ij}|$, the smallest factor that keeps the rotated volume in frame along this axis; for an in-plane rotation this is the factor $|\cos\theta| + |\sin\theta|$ in the plane and no zoom along $z$. The 2D model and the nnInteractive model do not zoom, because their transformed views are cut from the surrounding image or scan. Each training draw first selects a dataset uniformly and then one of its samples, so that large datasets do not dominate. An epoch has 500 iterations, after which the validation loss is computed on a fixed set of samples with the same number from every dataset.

\section{Evaluation Data} \label{sec:app-data}

\paragraph{Microscopy}

Tab.~\ref{tab:app-microscopy-data} lists the microscopy evaluation datasets. The in-domain (ID) datasets are part of $\mu$SAM2's training data, which EmbedWarp is trained on with the same training and validation splits; we evaluate on images or volumes that neither model was trained on. The out-of-domain (OOD) datasets were seen by neither $\mu$SAM2 nor EmbedWarp. In 2D, we evaluate 40 test images per dataset, or the full test split if it is smaller (10 images for Arvidsson, 12 for OrgaSegment). From each image, we take a central square crop, which is resized to $1024 \times 1024$ pixels. In 3D, we evaluate held-out views of $64 \times 512 \times 512$ voxels, 8 per dataset for the results per dataset and 4 per angle for the angle sweep. For automatic segmentation, datasets with volumes smaller than this view use a smaller one, about two thirds of the volume, so that the transformed view is filled with real image content. For EM, the CREMI score is computed without the background label.

\begin{table}[t]
\centering
\small
\begin{tabular}{@{}lllr@{}}
\toprule
Dataset & Split & Content & Evaluated \\
\midrule
\multicolumn{4}{@{}l}{\emph{2D LM (images)}} \\
DSB & ID & nuclei, fluorescence & 40 \\
LIVECell & ID & cells, phase contrast & 40 \\
NeurIPS CellSeg & ID & cells, mixed modalities & 40 \\
Arvidsson & OOD & nuclei, fluorescence & 10 \\
OrgaSegment & OOD & organoids, brightfield & 12 \\
DeepSeas & OOD & cells, phase contrast & 40 \\
\midrule
\multicolumn{4}{@{}l}{\emph{3D LM (views)}} \\
GoNuclear & ID & nuclei & 8 \\
NIS3d & ID & nuclei & 8 \\
PlantSeg Root & ID & cells & 8 \\
PlantSeg Ovules & OOD & cells & 8 \\
Platynereis Nuclei & OOD & nuclei & 8 \\
C. elegans Atlas & OOD & nuclei, $32 \times 128^2$ view & 8 \\
\midrule
\multicolumn{4}{@{}l}{\emph{3D EM (views)}} \\
CREMI & ID & neurons & 8 \\
AxonEM & ID & axons, $32 \times 352^2$ view & 8 \\
EMNeuron & ID & neurons, $20 \times 176^2$ view & 8 \\
ISBI2012 & OOD & neurons, $20 \times 352^2$ view & 8 \\
SynapseWeb & OOD & neurons, $28 \times 480^2$ view & 8 \\
NISB & OOD & neurons & 8 \\
\bottomrule
\end{tabular}
\caption{Microscopy evaluation datasets. Evaluated: number of test images (2D) or held-out views (3D). A view size is given where automatic segmentation uses a view smaller than $64 \times 512^2$ voxels.}
\label{tab:app-microscopy-data}
\end{table}

\paragraph{Medical imaging}

Tab.~\ref{tab:app-medical-data} lists the medical evaluation datasets. The ID datasets are part of nnInteractive's training pool, on which the adapter and EmbedWarp are trained; their evaluation volumes are held out from the training of both. We hold out the validation split of AMOS (CT), the test split of Prostate158, the last 20 cases of SegRap, the last 10 patients of CETUS and the first 10 scans of HVSMR. Volumes that the pool shares with an evaluation set through another dataset are removed from the pool by content. From every dataset of the remaining pool, two further volumes are held out for validation and checkpoint selection of both models. The OOD datasets are used for evaluation only; the CTSpine1K cases that stem from VerSe are excluded. We use only open datasets that are available without an access request.

From each dataset we evaluate 10 volumes, resampled to 1\,mm isotropic spacing. Objects are the connected components of each labeled structure with at least 1000 voxels, so that for example the two kidneys are separate objects. We evaluate every second object, up to 36 per dataset (41 for HVSMR), in a view of $192^3$ voxels centered on the object. Each object is evaluated under three rotations per regime (in-plane, orthogonal reslicing, oblique tilt), i.e.\ nine rotated views per object, which gives 271 objects and 2439 rotated views in total. Correction points are placed at the center of the largest missed and the largest falsely included connected component, determined in 3D. In addition to the Dice score, we report the normalized surface Dice (NSD) at a tolerance of 2\,mm and the 95th percentile of the Hausdorff distance (HD95) in Fig.~\ref{fig:nni-eval}.

\begin{table}[t]
\centering
\small
\setlength{\tabcolsep}{10pt}
\begin{tabular}{@{}llrr@{}}
\toprule
Dataset & Modality and structures & Struct. & Obj. \\
\midrule
\multicolumn{4}{@{}l}{\emph{ID}} \\
CETUS & 3D echo, left ventricle & 1 & 5 \\
AMOS & CT, abdominal organs & 15 & 36 \\
HVSMR & MRI, heart and vessels & 8 & 41 \\
SegRap & CT, head and neck organs & 22 & 36 \\
Prostate158 & MRI (T2), prostate & 1 & 10 \\
\midrule
\multicolumn{4}{@{}l}{\emph{OOD}} \\
MM-WHS & MRI, whole heart & 7 & 35 \\
CTSpine1K & CT, vertebrae & 13 & 36 \\
HaN-Seg & CT, head and neck organs & 15 & 36 \\
PDDCA & CT, head and neck organs & 6 & 29 \\
STS-3D & CBCT, teeth & 1 & 7 \\
\bottomrule
\end{tabular}
\caption{Medical evaluation datasets, 10 volumes each. Struct.: number of distinct labeled structures among the evaluated objects. Obj.: number of evaluated objects, each under nine rotations.}
\label{tab:app-medical-data}
\vspace{1.5em}
\end{table}

\section{Additional Experimental Details} \label{sec:app-experiments}

\paragraph{Promptable segmentation with $\mu$SAM2 in 3D}

In 3D, $\mu$SAM2 is prompted slice by slice. We evaluate every fourth slice of the view along $z$. In each slice, every object that is visible both in the acquired and in the transformed view receives one positive point at its center, the position inside the object that is farthest from its boundary. The mask decoder is applied to the slice of the embedding volume, and the masks of all prompted objects in the slice are merged into one instance segmentation, which is scored against the ground truth of the same objects. Predictions are restricted to the region of the transformed view that is covered by the acquired view. The same procedure is used in 2D, with the image in place of the slice.

\paragraph{Rotation regimes in medical imaging}

Tab.~\ref{tab:app-regimes} reports the medical results separately for the three rotation regimes. Direct Warp fails for in-plane rotations and orthogonal reslicing and is closest to re-encoding for oblique tilts, which are small rotations. EmbedWarp$^*$ recovers orthogonal reslicing and oblique tilts almost fully at the first point prompt and is weakest for in-plane rotations, where large angles are most frequent. After four correction rounds, it is within 0.04 Dice of re-encoding in every regime.

\begin{table}[t]
\centering
\small
\begin{tabular}{@{}lccc@{}}
\toprule
Regime & Re-Encode & Direct Warp & EmbedWarp$^*$ \\
\midrule
\multicolumn{4}{@{}l}{\emph{First point prompt}} \\
In-plane & 0.674 & 0.167 & 0.514 \\
Orthogonal & 0.678 & 0.183 & 0.658 \\
Oblique & 0.674 & 0.493 & 0.650 \\
All & 0.675 & 0.281 & 0.607 \\
\midrule
\multicolumn{4}{@{}l}{\emph{After four correction rounds}} \\
In-plane & 0.839 & 0.457 & 0.802 \\
Orthogonal & 0.844 & 0.515 & 0.808 \\
Oblique & 0.838 & 0.799 & 0.822 \\
All & 0.840 & 0.590 & 0.810 \\
\bottomrule
\end{tabular}
\caption{Dice per rotation regime for medical imaging, mean over the ten evaluation datasets (813 rotated views per regime).}
\label{tab:app-regimes}
\end{table}

\paragraph{Runtime}

Tab.~\ref{tab:app-runtime} lists the runtimes behind the runtime figure of the main paper. For each setting, we time three images or volumes of one dataset (DSB, GoNuclear, CREMI, AMOS) at batch size 1 for an in-plane rotation by $45^\circ$, after one warm-up pass. The view change is the time to obtain the embedding of the transformed view: resampling the input and encoding it (Re-Encode), resampling the embedding (Direct Warp), or resampling and correcting it (EmbedWarp). The views have $512^2$ pixels in 2D (the central crop of the image, resized to the $1024^2$ input of the encoder), $64 \times 512^2$ voxels for $\mu$SAM2 in 3D and $192^3$ voxels for nnInteractive. Loading data and models is not timed. The GPU is an NVIDIA A100 (MIG slice with 10\,GB); the CPU is an Intel Xeon Gold 6148 with 16 threads. The time for a point prompt does not depend on how the embedding was obtained. The time for automatic segmentation varies with the number of predicted objects, because it includes the post-processing. For nnInteractive it includes the encoder stages after the adapter, which is why the gain per view change is smaller there. A point prompt with the original nnInteractive, which runs its whole network for every prompt, takes 571\,ms on the GPU and 8.7\,s on the CPU.

\begin{table*}[t]
\centering
\small
\begin{tabular}{@{}llrrrrr@{}}
\toprule
Device & Step & Original & Re-Encode & Direct Warp & EmbedWarp & Speed-up \\
\midrule
\multicolumn{7}{@{}l}{\emph{2D LM (DSB, $512^2$)}} \\
GPU & View change & 175 $\pm$ 10\,ms & 175 $\pm$ 7\,ms & 2 $\pm$ 0\,ms & 6 $\pm$ 1\,ms & 29.2$\times$ \\
 & Automatic segmentation & 2.7 $\pm$ 1.3\,s & 2.3 $\pm$ 1.0\,s & 2.1 $\pm$ 1.0\,s & 2.2 $\pm$ 1.0\,s & \\
 & Point prompt (per object) & 14 $\pm$ 1\,ms & 14 $\pm$ 0\,ms & 14 $\pm$ 0\,ms & 14 $\pm$ 0\,ms & \\
CPU & View change & 786 $\pm$ 24\,ms & 789 $\pm$ 15\,ms & 24 $\pm$ 2\,ms & 50 $\pm$ 2\,ms & 15.8$\times$ \\
 & Automatic segmentation & 6.1 $\pm$ 2.5\,s & 5.2 $\pm$ 1.9\,s & 4.9 $\pm$ 1.8\,s & 5.1 $\pm$ 1.9\,s & \\
 & Point prompt (per object) & 29 $\pm$ 2\,ms & 29 $\pm$ 0\,ms & 28 $\pm$ 0\,ms & 29 $\pm$ 0\,ms & \\
\midrule
\multicolumn{7}{@{}l}{\emph{3D LM (GoNuclear, $64 \times 512^2$)}} \\
GPU & View change & 6.9 $\pm$ 0.0\,s & 7.0 $\pm$ 0.0\,s & 84 $\pm$ 0\,ms & 122 $\pm$ 0\,ms & 57.4$\times$ \\
 & Automatic segmentation & 240.7 $\pm$ 112.1\,s & 216.9 $\pm$ 101.7\,s & 186.5 $\pm$ 86.1\,s & 214.2 $\pm$ 78.8\,s & \\
 & Point prompt (per object) & 6 $\pm$ 0\,ms & 6 $\pm$ 0\,ms & 6 $\pm$ 0\,ms & 6 $\pm$ 0\,ms & \\
CPU & View change & 41.2 $\pm$ 1.0\,s & 38.2 $\pm$ 6.4\,s & 6.1 $\pm$ 0.1\,s & 7.2 $\pm$ 0.0\,s & 5.3$\times$ \\
 & Automatic segmentation & 750.0\,s & 497.8\,s & 392.6\,s & 509.3\,s & \\
 & Point prompt (per object) & 29 $\pm$ 4\,ms & 27 $\pm$ 4\,ms & 31 $\pm$ 7\,ms & 30 $\pm$ 7\,ms & \\
\midrule
\multicolumn{7}{@{}l}{\emph{3D EM (CREMI, $64 \times 512^2$)}} \\
GPU & View change & 7.0 $\pm$ 0.0\,s & 7.0 $\pm$ 0.0\,s & 90 $\pm$ 0\,ms & 147 $\pm$ 24\,ms & 47.6$\times$ \\
 & Automatic segmentation & 128.2 $\pm$ 10.0\,s & 131.2 $\pm$ 3.5\,s & 80.8 $\pm$ 13.6\,s & 64.1 $\pm$ 14.4\,s & \\
 & Point prompt (per object) & 13 $\pm$ 1\,ms & 12 $\pm$ 1\,ms & 13 $\pm$ 0\,ms & 13 $\pm$ 0\,ms & \\
CPU & View change & 45.8 $\pm$ 2.1\,s & 39.1 $\pm$ 7.7\,s & 6.4 $\pm$ 0.1\,s & 7.8 $\pm$ 0.5\,s & 5.0$\times$ \\
 & Automatic segmentation & 276.1\,s & 189.1\,s & 245.8\,s & 254.7\,s & \\
 & Point prompt (per object) & 29 $\pm$ 11\,ms & 32 $\pm$ 7\,ms & 35 $\pm$ 13\,ms & 33 $\pm$ 9\,ms & \\
\midrule
\multicolumn{7}{@{}l}{\emph{Medical (AMOS, $192^3$)}} \\
GPU & View change & 360 $\pm$ 0\,ms & 376 $\pm$ 0\,ms & 16 $\pm$ 0\,ms & 40 $\pm$ 0\,ms & 9.4$\times$ \\
 & Point prompt (per object) & 370 $\pm$ 0\,ms & 370 $\pm$ 0\,ms & 370 $\pm$ 0\,ms & 376 $\pm$ 0\,ms & \\
CPU & View change & 4.6 $\pm$ 0.0\,s & 5.1 $\pm$ 0.0\,s & 2.4 $\pm$ 0.0\,s & 3.4 $\pm$ 0.0\,s & 1.5$\times$ \\
 & Point prompt (per object) & 6.0 $\pm$ 0.0\,s & 6.0 $\pm$ 0.0\,s & 6.0 $\pm$ 0.0\,s & 6.0 $\pm$ 0.0\,s & \\
\bottomrule
\end{tabular}
\caption{Runtimes (mean $\pm$ standard deviation) per setting, with the dataset and view size in parentheses. View change: obtaining the embedding of the view (Original: encoding the acquired view; the other columns: the view rotated in-plane by $45^\circ$), over three images or volumes. Automatic segmentation: the decoder and post-processing on the full view (one volume for 3D on the CPU). Point prompt: one positive point for one object, over up to ten objects per image or volume (one per volume for medical imaging). Speed-up: Re-Encode relative to EmbedWarp for the view change.}
\label{tab:app-runtime}
\end{table*}

\paragraph{Architecture ablation}

The ablation changes one property of the 2D model at a time: the number of channels (32, 64 or 256 instead of 128), the number of residual blocks (2 instead of 4), FiLM conditioning (residual blocks without it), and the Fourier features (the angle in radians instead). Every variant is trained like the 2D model, for 100k iterations on the same data. The variants are evaluated under rotation at the original scale on the six 2D datasets. Automatic segmentation uses up to 100 test images per dataset (50 for DSB and NeurIPS CellSeg, 10 for Arvidsson, 12 for OrgaSegment), promptable segmentation 10 images per dataset. Tab.~\ref{tab:app-ablation} lists the results. The forward time is measured on the GPU at batch size 1, compiled and in bfloat16.

\begin{table}[t]
\centering
\small
\setlength{\tabcolsep}{3.5pt}
\begin{tabular}{@{}lrrcccc@{}}
\toprule
 & & & \multicolumn{2}{c}{Automatic} & \multicolumn{2}{c}{Promptable} \\
\cmidrule(lr){4-5} \cmidrule(l){6-7}
Variant & Params & Time & ID & OOD & ID & OOD \\
\midrule
EmbedWarp & 1.27M & 3.1\,ms & 0.593 & 0.466 & 0.542 & 0.808 \\
32 channels & 0.10M & 1.8\,ms & 0.552 & 0.467 & 0.517 & 0.854 \\
64 channels & 0.34M & 2.1\,ms & 0.573 & 0.458 & 0.542 & 0.831 \\
256 channels & 4.90M & 5.2\,ms & 0.598 & 0.479 & 0.545 & 0.843 \\
2 blocks & 0.67M & 2.1\,ms & 0.588 & 0.482 & 0.546 & 0.812 \\
No FiLM & 1.25M & 2.8\,ms & 0.584 & 0.455 & 0.535 & 0.771 \\
No Fourier & 1.25M & 3.0\,ms & 0.586 & 0.478 & 0.546 & 0.805 \\
\bottomrule
\end{tabular}
\caption{Architecture ablation of the 2D model: SA50 under rotation, mean over the three ID and the three OOD datasets. Time: one forward pass of the model.}
\label{tab:app-ablation}
\end{table}

\paragraph{Comparison to AnyUp}

We use the released multi-backbone AnyUp model without retraining. For each test image (40 per dataset, 10 for Arvidsson and 12 for OrgaSegment), AnyUp upsamples the $64 \times 64$ embedding of the acquired view to $256 \times 256$, guided by the acquired view resized to $512 \times 512$ pixels with the normalization AnyUp expects. The upsampled embedding is resampled by $T$ and averaged to $64 \times 64$ positions, the size the decoders expect. Direct Warp resamples the $64 \times 64$ embedding by $T$ with bilinear interpolation. The two finer feature levels that the mask decoder reads are resampled by $T$ in every condition, so the conditions differ only in the embedding.